\documentclass{article}

\usepackage[final,nonanonymous]{neurips_2026}  

\makeatletter
\renewcommand{\@noticestring}{%
  Accepted at the AIWILD Workshop at the 40th Conference on Neural
  Information Processing Systems (NeurIPS 2026).%
}
\makeatother

\usepackage[utf8]{inputenc}
\usepackage[T1]{fontenc}
\usepackage{hyperref}
\usepackage{url}
\usepackage{booktabs}
\usepackage{amsfonts}
\usepackage{nicefrac}
\usepackage{microtype}
\usepackage{array}
\usepackage{ragged2e}
\usepackage{fancyvrb}
\usepackage{graphicx}
\usepackage{enumitem}
\usepackage{fontspec}
\setlist[itemize]{leftmargin=1.1em,itemsep=0pt,topsep=1pt,parsep=0pt}

\newfontfamily\boxmono{DejaVuSansMono.ttf}[Scale=0.86]

\newcolumntype{L}[1]{>{\RaggedRight\arraybackslash}p{#1}}

\DefineVerbatimEnvironment{codeblk}{Verbatim}%
  {fontsize=\footnotesize,formatcom=\boxmono,xleftmargin=6pt,%
   commentchar=\%,samepage=true}

\newcommand{\DF}{\texttt{DERIVES\_\allowbreak FROM}}
\newcommand{\GB}{\texttt{GOVERNED\_\allowbreak BY}}
\newcommand{\CSB}{\texttt{CAN\_\allowbreak SLICE\_\allowbreak BY}}
\newcommand{\SL}{\texttt{SLICES}}
\newcommand{\HD}{\texttt{HAS\_\allowbreak DIMENSION}}
\newcommand{\GVO}{\texttt{GROUPS\_\allowbreak VALUES\_\allowbreak OF}}
\newcommand{\IT}{\texttt{INVOKES\_\allowbreak TOOL}}
\newcommand{\UM}{\texttt{USES\_\allowbreak METRIC}}
\newcommand{\FE}{\texttt{FEEDS}}
\newcommand{\EM}{\texttt{EXPOSES\_\allowbreak MEASURE}}
\newcommand{\CO}{\texttt{COMPOSES}}
\newcommand{\ED}{\texttt{EQUIVALENT\_\allowbreak DIM}}
\newcommand{\CE}{\texttt{Capability.\allowbreak examples}}
\newcommand{\amg}{\texttt{metric\_\allowbreak analysis}}

\title{Reliability for Analytics Agents:\\
One-Hop Retrieval, Deterministic Computation,\\
and Single-Source Truth Maintenance}

\author{%
  Dong Hyeon Park\\
  Amazon\\
  \texttt{parkdh@amazon.com}\\
  \And
  Yikai Zhao\\
  Amazon\\
  \texttt{yikai@amazon.com}\\
  \And
  Saurabh Pandey\\
  Amazon\\
  \texttt{saurabpd@amazon.com}\\
  \AND
  Pradeep Kumar Misra\\
  Amazon\\
  \texttt{pkmisra@amazon.com}\\
  \And
  Arun Bhat Kottur\\
  Amazon\\
  \texttt{bhatarun@amazon.nl}\\
}

\begin{document}

\maketitle

\begin{abstract}
An analytics agent answering questions over business metrics can fail in two
ways that matter operationally: it returns a confidently wrong number, and it
drifts silently out of correctness as the definitions underneath it change. We treat
both as reliability problems and address them in the agent's \emph{knowledge
substrate} rather than its prompt. We present a metric-centered knowledge graph
in which every question lands on one typed \textsc{Metric} node; the agent reads
only that node's one-hop context --- guardrails, sliceable dimensions, the
matched slice --- and delegates all arithmetic to a deterministic engine that
walks the derivation cone to full depth. Governance is a first-class node collected at
every node the engine grounds through, so scope refusals and mandated formulas
fire before an answer is produced rather than being hoped for in top-$k$
retrieval. Treating vocabulary as a node property and computation as graph
structure confines every fact to exactly one node.

We evaluate on a supply-chain reporting domain
against a prose-skill baseline and a typed-metrics-store ablation. Across three
language models and 39 questions with numeric references (1,999 runs), the graph answers
82--90\% within a 0.5\% tolerance versus 67--75\% for the baseline, using 1--2
data-tool calls per question instead of 11--15, 3.0--7.3$\times$ fewer tokens,
and 4.4--5.5$\times$ lower latency; it answered without a human turn on
98--100\% of runs, and on the 25 runs where the graph lacked the data it
declined and said what was missing rather than answering from the wrong source.
A second, pre-registered study measures drift directly: because each fact has one
home, a semantic change is a single-site edit, where the prose baseline requires a
median of 16 and up to 96 edit sites across six change requests --- leaving up to
95 latent contradictions if one copy is missed, against zero. We formalize the type
system and traversal contract and report where the design does not win.
\end{abstract}

\begin{figure}[t]
\centering
\includegraphics[width=\textwidth]{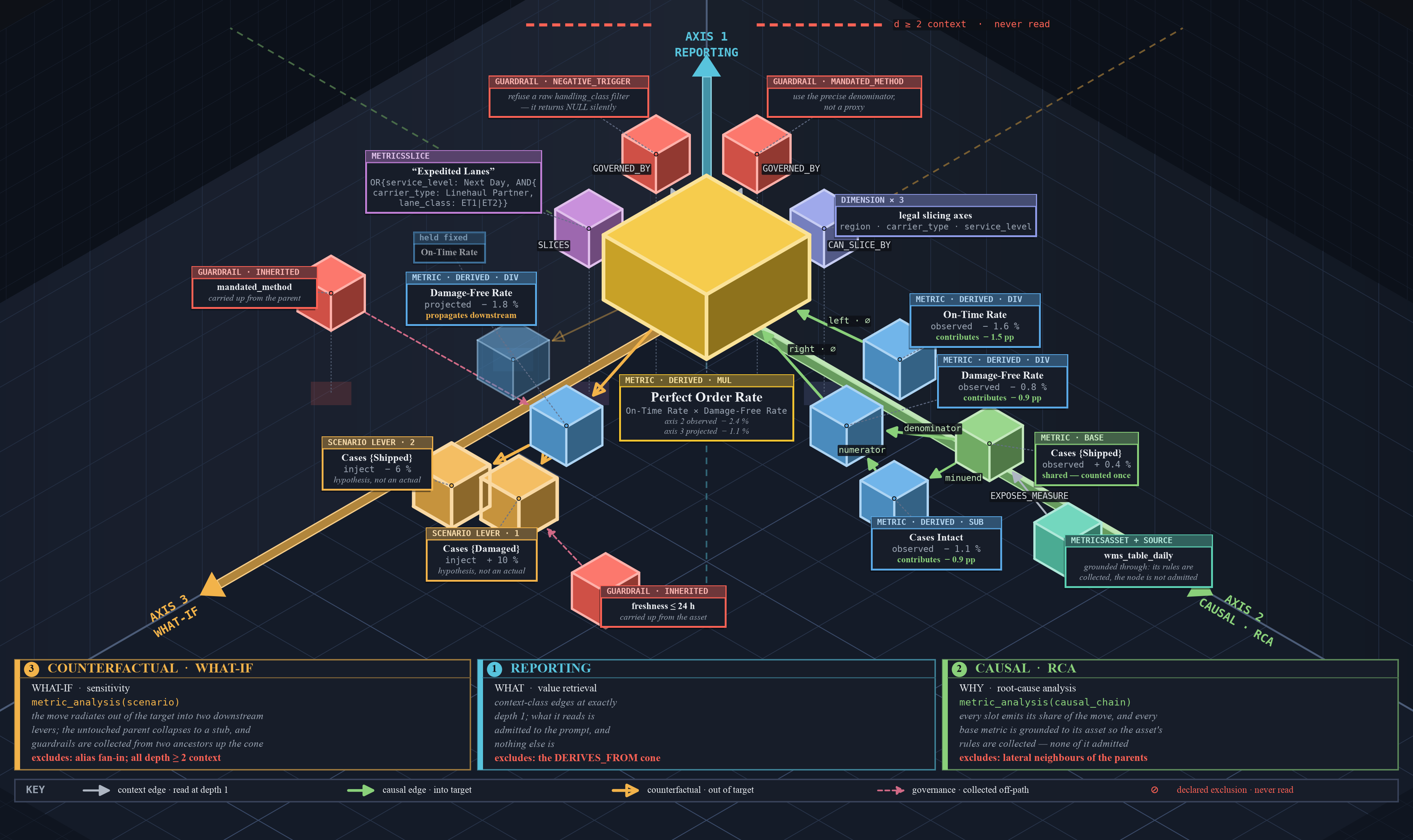}
\caption{\textbf{One \texttt{Metric} vertex, expanded along three axes ---
Table~\ref{tab:decision} drawn on the graph.} The query lands on \emph{Perfect
Order Rate}, where three axes meet; depth is distance out along each rail.
\textbf{Reporting} (up) reads depth-1 context only --- guardrails, the matched
\texttt{MetricsSlice}, sliceable dimensions. \textbf{Causal / RCA} (right) walks
the \DF{} cone with every parent contributing \emph{into} the target.
\textbf{Counterfactual} (left) mirrors those same slots but radiates \emph{out}
to hypothesized levers, holding the untouched parent fixed. Each panel states
what its axis must \emph{not} read. The instance shown is the one recorded in
App.~\ref{app:instance}.}
\label{fig:axes}
\end{figure}

\section{Introduction}
\label{sec:intro}

Language-model agents are increasingly pointed at business metrics,
where the question is not whether an answer reads well but whether the number is
right. Such an agent is asked three things repeatedly: what a quantity is, why it
moved, and what would happen if an input changed. Two failure
modes dominate in such settings, and they differ in kind. The first is local: the agent
reassembles arithmetic out of retrieved prose and returns a confidently wrong
number. The second is temporal: the definitions underneath it change --- a
formula is redefined, a guardrail is tightened, a dimension is added --- and the
agent drifts out of correctness with nothing visibly breaking.

Retrieval-augmented pipelines~\citep{lewis2020rag} address the first failure mode
and aggravate the second. When a metric's definition, computation, and governing
rules all live in prose, one semantic change is scattered across every passage that
restated it; each must be found and re-embedded, and a missed copy becomes a
silently wrong answer that retrieval will sometimes prefer to the corrected one.

We treat both failure modes as properties of the agent's \emph{knowledge
substrate} rather than of its prompt. Metric knowledge is stored as a typed graph
centered on \textsc{Metric} nodes: every question lands on exactly one node, the
agent reads only that node's one-hop context, and a deterministic engine walks the
derivation cone to full depth for the arithmetic. Governance is a first-class node
type collected at every node the engine grounds through, so a scope refusal or
mandated formula fires before an answer is produced instead of depending on top-$k$
retrieval. Because a fact is admitted only where its type belongs, each fact has
one home, and a semantic change is a single edit rather than a search.

\paragraph{Contributions.}
\begin{itemize}
  \item A metric-centered graph schema with an explicit retrieval contract ---
        one-hop context for the model, full-depth deterministic computation for
        the engine --- resting on two commitments: vocabulary is a node property
        and computation is graph structure rather than per-metric code
        (Section~\ref{sec:commitments}).
  \item Governance as structurally bound nodes rather than retrieved prose,
        collected along the grounding path so fail-closed checks precede any
        answer (Section~\ref{sec:retrieval}).
  \item A runtime evaluation on a supply-chain
        reporting domain --- 1,999 runs, three language models, 39
        questions with numeric references --- in which the graph
        answers 82--90\% within a 0.5\% tolerance against 67--75\% for a
        prose-skill baseline, using 1--2 data-tool calls per question instead of
        11--15 (Section~\ref{sec:results}).
  \item A pre-registered census that treats the cost of a semantic change as a
        measurable quantity, \emph{blast radius}: the number of distinct edit
        sites one change requires. The prose skill needs a median of 16 and up to
        96; the graph needs 1 (Section~\ref{sec:results}).
  \item An explicit account of where the design does not win and what these
        studies cannot establish (Section~\ref{sec:limitations}), and a recipe
        for instantiating the framework on a new domain
        (Appendix~\ref{app:invariants}).
\end{itemize}

\section{Related work}
\label{sec:related}

Retrieval-augmented generation established the retrieve-then-generate pattern for
knowledge-intensive tasks~\citep{lewis2020rag}, and GraphRAG adds graph structure
\emph{over a corpus}, summarizing communities to serve global
queries~\citep{edge2024graphrag}. Both retrieve text. Our substrate retrieves
typed nodes and hands computation to an engine: the graph is not an index over
prose but the authoritative representation of the metric semantics, which is
what makes a fact editable in one place. Surveys of combining language models
with knowledge graphs map this design space more
broadly~\citep{pan2024unifying}.

Keeping the arithmetic exact is a second, separate concern. Transformers are
unreliable at
multi-step compositional computation~\citep{dziri2023faith}. PAL~\citep{gao2023pal}
and Program-of-Thoughts~\citep{chen2023pot} respond by delegating computation to
an interpreter and keeping the model for translation. We adopt the same division
of labor but move it one level deeper: the computation is not code the model
writes per question, it is graph structure the author declares once, so a
formula cannot be re-derived differently on a later run.

The agent literature supplies the loop rather than the contract. ReAct
interleaves
reasoning and acting~\citep{yao2023react} and Toolformer learns when to invoke
tools~\citep{schick2023toolformer}; $\tau$-bench evaluates tool-agent-user
interaction in realistic domains~\citep{yao2024taubench}. Our contribution is not
another agent loop but a retrieval contract that bounds what the loop is
permitted to read, which is what is intended to make its behavior predictable.

Closer to our setting, text-to-SQL benchmarks target
schema-to-query translation and score execution
accuracy~\citep{yu2018spider,li2023bird}. Those benchmarks hold semantics fixed.
Our maintenance study varies them, and prices what a definition change costs ---
a dimension a fixed-schema benchmark cannot expose.

Our vocabulary for the maintenance problem is older than any of this. The term
truth maintenance is Doyle's~\citep{doyle1979tms};
assumption-based TMS tracks justifications so that beliefs can be revised
consistently~\citep{dekleer1986atms}. We borrow the goal --- after a revision, no
surviving statement contradicts the new fact --- and apply it to an agent's
knowledge store, using blast radius as its operational analogue.

Finally, taxonomies of multi-agent language
model failures catalogue the ways such systems break in
practice~\citep{cemri2025why}. Maintenance drift belongs on that list: it appears
only over time, and single-shot benchmarks cannot see it.

\section{A metric-centered knowledge graph}
\label{sec:method}

\subsection{Question types and the answer path}
\label{sec:answers}

The graph is built around four kinds of question a business user actually asks
--- \textsc{what} a metric's value was, \textsc{why} it changed, \textsc{what-if}
an input moved, and, planned, \textsc{forecast} where it is heading
(Table~\ref{tab:qtypes}) --- and it answers all of them outward from one landing
point.

All four are produced by the same path through the graph, walked once below.

Regardless of domain, a question takes five steps:

\begin{itemize}
  \item \textbf{Resolve} --- The natural-language phrase matches a node's
        \texttt{aliases} (or a MetricsSlice's aliases plus its \SL{} edge) and
        \textit{lands on a Metric node}.
  \item \textbf{Classify} --- The question is matched against \CE{} to pick the
        analytical procedure.
  \item \textbf{Read context} --- The agent reads the metric's
        \textit{one-hop neighborhood}: its guardrails (method mandates, scope
        refusals, disambiguations), its sliceable dimensions, and any matched
        slices.
  \item \textbf{Walk the cone} --- A deterministic engine recurses the metric's
        \DF{} computation graph to whatever depth the math requires, collecting
        guardrails at every node it grounds through.
  \item \textbf{Constrain \& render} --- The agent applies the collected
        governance (fail-closed on out-of-scope, mandated formulas, validation
        checks) and renders the answer.
\end{itemize}

The graph handles the correctness-critical middle (steps 3--5)
deterministically; the LLM does language at the boundaries (steps 1--2 and
rendering). Figure~\ref{fig:path} shows the path at the layer level; the compute
step it abbreviates is expanded in Figures~\ref{fig:onehop}
and~\ref{fig:rca}.

Producing that path requires three kinds of knowledge --- what can be measured,
which procedure runs, and what rules constrain it --- which is exactly the layer
split.

\subsection{Ontology: layers, nodes, and edges}
\label{sec:layers}

The ontology splits into three layers: a \emph{metric substrate} (what can be
measured and how each number is computed), a \emph{method} layer (which procedure
runs, with which tools), and a \emph{governance} layer (the rules that constrain
how a metric may be computed, sliced or scoped). Table~\ref{tab:layers} lists the
node types populating each. Only the first is what the user asks \textit{about};
the other two are \textit{how} the graph produces a trustworthy answer.

\noindent \textbf{Governance serves the answer; it is not a compliance-question surface.}
A Guardrail is never something the agent ``answers about.'' It constrains the
What / Why / What-if computation --- a mandated formula, a fail-closed scope, a
disambiguation of an ambiguous term --- so the number the agent returns is
right.

The layers connect in exactly two places. First, \textit{method $\rightarrow$
data}: the method layer references the
substrate through the Metric it uses and through the engine that walks the
computation edges at runtime. Second, \textit{rules $\rightarrow$ everything}:
governance attaches to both layers through a single edge type (\GB{}), so one
rule constrains a data node \textit{and} a method node without duplication.
Vocabulary is an attribute of substrate nodes, not a third seam
(Section~\ref{sec:landing}).

Each layer is populated by a small set of typed nodes and edges, every one
carrying a contract telling the agent when to read it. The ten node types, with
those contracts, are listed in Table~\ref{tab:nodetypes}.
\label{sec:nodetypes}

The twelve edge types are listed in Table~\ref{tab:edgetypes}, and they fall
into three classes that drive the retrieval model
(Section~\ref{sec:retrieval}): \textbf{context} edges are read at one hop, the
\textbf{compute} edge is walked to full depth by the engine, and
\textbf{routing} edges carry the agent from a classified question to a tool.

\textbf{Two things are deliberately \textbf{\textit{not}} edges.} Vocabulary
resolution is not a graph hop --- words are aliases on nodes. Question
classification is not a hop --- it matches \CE{} directly. Keeping both out of
the edge set keeps edges about \textit{structure} (lineage, governance,
composition), not language.

Two properties of this type system do disproportionate work --- they are what
let a single engine and a single retrieval rule serve every metric. The next
section makes them explicit.

\subsection{Two design commitments}
\label{sec:commitments}

\label{sec:landing}
The first commitment concerns how language lands: vocabulary is a property of a
node, not a node type of its own. A word that names a whole quantity is an \textbf{alias} on the Metric it names
--- natural language lands directly, with no intermediate hop. A word that names
a filtered sub-population is a \textbf{MetricsSlice}: the filter lives in its
\texttt{predicate}, and its \SL{} edge is the one hop to the metric.
Figure~\ref{fig:vocab} shows the two routes.

A filtered word must be a slice rather than a flat alias because many words
name the same underlying measure but mean different things because each
pins a different value on a hierarchy. If they were all aliases on one metric
they would be indistinguishable --- each would return the un-\textit{filtered}
total. A slice keeps the per-word filter intact, and a word that must be both
summed \textit{and} grouped is served by one node. Compound predicates (an OR of
a leaf and a nested AND) are exactly what a flat alias cannot carry (one is
recorded in Appendix~\ref{sec:compound}).

\label{sec:walking}
The second commitment concerns how computation is expressed: it lives in edges
rather than in per-metric code. A \textbf{base} metric is a typed handle onto a raw measure --- read, not
computed. A \textbf{derived} metric is pure arithmetic expressed entirely as
\DF{} edges, each carrying the filter that selects the row(s) of its parent it
consumes. Two consequences follow. The primitive set stays tiny: however many
derived metrics exist, they are all math over a handful of base measures, and
adding a ratio is one node plus two edges with no new wiring. And one generic
engine walks everything, because computation lives in edges rather than bespoke
code --- a single tool recurses any metric's cone for Why, What-if and anomaly
detection, so the author declares \textit{structure} and the engine supplies
\textit{behavior}.

\noindent \textbf{\texttt{formula} is display-only.} A metric may carry a human-readable
formula string, but the authoritative definition is always the \DF{} edges.

\label{sec:grounding}
Two further rules ensure derivations ground cleanly.

Resolution is data-surface-aware rather than column-name-aware: the same column
name can back distinct axes with disjoint value domains, so each Dimension binds
to a \texttt{(surface, column)} pair. And cross-surface joins require an explicit
equivalence edge --- when two surfaces name the same facet differently, an \ED{}
edge records the equivalence, queried undirected because it is symmetric.

With language landing on nodes and math living in edges, retrieval reduces to
one rule: read context at one hop, hand the cone to the engine.

\subsection{The retrieval contract}
\label{sec:retrieval}

Every question lands on a Metric node and knowledge is assembled from its
\textbf{one-hop neighborhood only}. The distinction that matters is between two
edge classes. \textbf{Context edges} at depth 1 assemble what the model reads ---
guardrails, dimensions, the matched slice, provenance --- and deliberately do not
fan out laterally, since lateral neighbours are noise. \textbf{Compute edges},
the \DF{} cone, are walked to full depth by the engine internally: this is the
metric's own math, consumed by a deterministic calculator and never dumped into
context.

This split resolves the tension between ``one hop'' and the multi-level lineage
that Why and What-if require. It also keeps the payload small: from a typical
metric the one-hop context is a handful of nodes, whereas a breadth-first
two-hop expansion runs through the high-degree base metrics and pulls in
essentially the entire substrate plus its governance.

\label{sec:rca}
A Why (RCA) question makes the split concrete. The agent lands on the metric and reads its one-hop guardrails as context; then
the engine walks the computation cone to full depth, decomposing the change into
per-node contributions and ranking drivers. Figure~\ref{fig:rca} shows the shape
of that traversal schematically.

\textbf{The traversal is ontology-agnostic by construction.} The engine
dispatches on edge and node \emph{types} --- it recurses \DF{}, collects \GB{}
guardrails at each node it grounds through, reaches raw measures via \EM{} ---
and never on a metric, column or domain name. Nothing in it is specialized to
this instance, and there is no per-metric code for a new domain to port: the
same engine walks any catalog authored against the same schema, which is why
instantiating the framework elsewhere is authoring work rather than engine work
(Appendix~\ref{app:invariants} gives the recipe). That is also what keeps the
substrate lean --- a handful of base measures plus derivation edges, with the
behavior supplied once by the engine rather than re-implemented per metric. In
the evaluated instance the engine walked only the derivation cone of the target
metric, decomposing the move into per-node contributions; no other node in the
catalog entered the LLM's window, though a multi-hop expansion would have
dragged in a large share of it.

\label{sec:safety}
One safety requirement follows from reading at a single hop. Because governance
often attaches to a metric's \textit{parents} (a freshness
rule on the asset, a scope refusal on a dimension), a landing metric may carry
no direct guardrail of its own. The engine must therefore \textbf{collect \GB{}
guardrails at every node it grounds through} (metric $\rightarrow$ parents
$\rightarrow$ assets $\rightarrow$ filtered dimensions), and always-on domain
checks (e.g., regional scope, data freshness) must fire before any traversal.
Otherwise a metric-centered retriever could return a confident answer for a
scope it should refuse.

\label{sec:decision}
Table~\ref{tab:decision} states the resulting contract per question type.

\begin{table}[t]
\centering
\caption{The retrieval contract, per question type.}
\label{tab:decision}
\small
\begin{tabular}{@{}L{1.97cm}L{4.33cm}L{3.39cm}L{3.31cm}@{}}
\toprule
\textbf{Question} & \textbf{Read at one hop (context)} & \textbf{Ignore} & \textbf{Engine} \\
\midrule
\textbf{Always first} &
Domain scope + freshness checks; resolve phrasing $\rightarrow$ landing metric.
Fail closed on out-of-scope. & --- & --- \\
\addlinespace[2pt]
\textbf{WHAT} &
Calc-mandate guardrails; sliceable axes; matched slice; validity predicates. &
The compute cone; depth $\geq$ 2. & value lookup \\
\addlinespace[2pt]
\textbf{WHY (RCA)} &
Metric guardrails (e.g., mandated-denominator rules). &
Lateral neighbors of parents. & cone-walk, causal decomposition \\
\addlinespace[2pt]
\textbf{WHAT-IF} &
Metric guardrails \textit{plus} inherited guardrails from up the cone. &
Alias fan-in; depth $\geq$ 2 context. & cone-walk, change propagation \\
\bottomrule
\end{tabular}
\end{table}
Figure~\ref{fig:axes} draws the same contract on the graph itself: one metric
vertex at the corner of three expansion axes, the axis selected by question
type.

That is the whole retrieval contract. The same knowledge could of course live in
prose or in RAG chunks; Appendix~\ref{app:whygraph} sets the graph against those
alternatives on the dimensions that matter once knowledge starts changing. The
rest of this paper measures what the contract buys.

\section{Experimental setup}
\label{sec:setup}

Two studies measure this design against the alternatives it was built to beat: a
runtime evaluation of 1,999 agent runs, and a pre-registered maintenance census.
Both run on the simulated supply-chain reporting instance recorded in
Appendix~\ref{app:instance}: the warehouse, the metric catalog, the prose skill
document, and the question set with its reference answers are all constructed
artifacts, and \textbf{Data availability} below states exactly what that does
and does not license.

\paragraph{Architectures.} Three systems answer the same questions against the
same warehouse, differing in where business knowledge lives and who computes the
answer. The \emph{Baseline} loads a prose skill document per run, retrieves
through a SQL semantic layer, and has the model write Python in a code
interpreter under a planner/executor split. The \emph{Metrics Store} keeps that
prose skill but swaps retrieval for a typed metrics store and computation for a
deterministic derivation engine; it is the closest thing here to a controlled
ablation, since image, prose skill and topology are held fixed. The
\emph{Context Graph} is the design of Section~\ref{sec:method}: a typed metric
graph resolved per question, no prose skill, one graph walk, a single agent.
Appendix~\ref{app:method} gives the full comparison.

\paragraph{Protocol.} The runtime study draws on 66 questions over the instance,
each carrying a numeric reference answer and the SQL that produced it; 46 were
run and 39 scored. Runs are planned over the 46 run questions across three
architectures $\times$ 3 models $\times$ 5 repeats, giving 2,070 planned, of
which 1,999 executed. A run is correct
within a 0.5\% relative tolerance. Runs are strictly serial with a fresh session
each, no shared memory or conversation state. The maintenance study is a
pre-registered census: for each of six change requests it counts the distinct
edit sites each system requires, with the rubric frozen beforehand. Question
selection, the shared-image control, denominators, and instrumentation caveats
are in Appendix~\ref{app:method}.

\noindent\textbf{Data availability.} \emph{Both studies, and every example in
this paper, run on simulated data.} The metrics, tables, columns, dimension
values, formulas, predicates, routing entries and numeric magnitudes shown in
the body, the figures and the appendices describe the constructed supply-chain
reporting instance of Appendix~\ref{app:instance}. They are not stand-ins for
deployed identifiers, and their structure is not that of any deployed graph: the
derivation shapes, the compound predicate and the routing table were written for
this paper. No deployed metric definition, formula, column name, category value
or catalog structure is reproduced or recoverable from them.

The measurements of Section~\ref{sec:results} were taken on that same instance.
The warehouse the three architectures query is synthetic, the prose skill
document the two baselines load was written for this study, and the question set
and its reference answers were authored against that data rather than drawn from
a production question log. The three architectures are therefore compared under
controlled conditions in which the data, the knowledge stores and the questions
are all fully specified and auditable --- which is what makes the deterministic
re-checks of Section~\ref{sec:runtime} and the frozen-rubric census of
Section~\ref{sec:maintenance} possible at all --- and the reported magnitudes
should be read as properties of that setting rather than as predictions for
live business data, real user phrasing, or a production-scale catalog.
Section~\ref{sec:limitations} states the resulting limits.

\section{Results}
\label{sec:results}

\subsection{Runtime results}
\label{sec:runtime}

\begin{table}[t]
\centering
\caption{\textbf{Accuracy} --- share of runs whose answer matches the reference
within 0.5\%.}
\label{tab:accuracy}
\footnotesize
\setlength{\tabcolsep}{4pt}
\begin{tabular}{@{}L{1.75cm}L{1.85cm}L{2.05cm}L{1.9cm}@{}}
\toprule
\textbf{Model} & \textbf{Baseline} & \textbf{Metrics Store} & \textbf{Context Graph} \\
\midrule
Opus 4.6 & 75\% (146/194) & not scored end-to-end & 89\% (168/189) \\
\addlinespace[2pt]
Opus 4.8 & 67\% (129/192) & not scored end-to-end & 82\% (152/185) \\
\addlinespace[2pt]
Sonnet 5 & 71\% (139/195) & not scored end-to-end & 90\% (165/184) \\
\addlinespace[2pt]
All planned runs & 75 / 66 / 71\% & --- & 86 / 78 / 85\% \\
\bottomrule
\end{tabular}
\end{table}

\begin{table}[t]
\centering
\caption{\textbf{Organization efficiency} --- cost of using and of maintaining
the knowledge.}
\label{tab:orgeff}
\small
\begin{tabular}{@{}L{3.55cm}L{3.15cm}L{3.15cm}L{3.15cm}@{}}
\toprule
\textbf{Measure} & \textbf{Baseline} & \textbf{Metrics Store} & \textbf{Context Graph} \\
\midrule
Data-tool calls per answered run & 11.1 / 14.2 / 14.7 & 11.2 / 10.6 / 11.8 & 1.9 / 1.9 / 1.1 \\
\addlinespace[2pt]
Tokens per run & 335k / 782k / 900k & --- & 113k / 133k / 123k \\
\addlinespace[2pt]
Answered with no human turn & 99 / 74 / 92\% & 99 / 67 / 98\% & 100 / 98 / 100\% \\
\addlinespace[2pt]
Edit sites per change (median, 6 changes) & 16 & --- & 1 \\
\bottomrule
\end{tabular}

\vspace{3pt}
\begin{minipage}{\textwidth}
\footnotesize\itshape
Values are Opus 4.6 / Opus 4.8 / Sonnet 5 where a row is condensed. Accuracy is
reported on own-path runs, with the unconditional all-planned-runs row beneath
it; edit sites are the maintenance census. Denominators, latency
instrumentation, and the shared-image control are detailed in
Appendix~\ref{app:method}.
\end{minipage}
\end{table}

\noindent\textbf{Accuracy.} Most accurate of the end-to-end scored
architectures on every model, 82--90\% across the full set, 14--19 points above
the Baseline, and ahead on all three under both denominators.
Determinism also made the test set auditable: four references no
architecture had matched were re-checked against their own SQL, failed, and were
excluded --- a level effect on all three.

\noindent\textbf{Effort.} Median wall-clock time per answered question is
24--30\,s against the Baseline's 131--144\,s, a 4.4--5.5$\times$ gap
(Table~\ref{tab:latency}). 1--2 tool calls per question instead of 11--15, and
3.0--7.3$\times$ fewer tokens per task. We attribute this to three
things the third architecture changes together: schema-discovery payloads, the
per-run skill document and the planner/executor split all disappear. Two of the
three are commitments of this design --- Appendix~\ref{app:whygraph}'s
replacement of prose as the knowledge source, and Section~\ref{sec:answers}'s
single answer path --- so the bundle is largely the design; untested is context
depth, which no architecture varied. The middle architecture bounds how much
needs no graph: typed retrieval and a deterministic engine alone reach 80--92 s
and a 1.4--2.7$\times$ token reduction on the shared questions. That is a floor,
not an estimate, since it answered through its own path in only 29--64\% of
tool-using runs and fell back to the Baseline path otherwise. The Context Graph
also answered without a human turn on 98--100\% of runs; on Opus 4.8, where the
gap is widest, 2\% of its runs needed a turn against 26\% for the Baseline and
33\% for the Metrics Store --- a measured difference, though its mechanism
is inferred, and a competing explanation runs the other way: exposed dimension
lists may invite the model to surface resolvable ambiguity. On 25
runs where the graph lacked the data the agent declined and said what was
missing rather than answering from the wrong source --- an absent record, not a
Guardrail firing.

\noindent\textbf{Where it does not win.} On the nine questions all three
architectures could serve, Sonnet 5 reads 84\% against the Metrics Store's 45 of
45 --- typed determinism without a graph beating the graph outright. The deficit
is two questions both Opus models answer correctly from the identical graph; on
the larger, all five runs computed from a distance delta of $\approx$53 where the
reference derives from 47.6. An arithmetic intermediate is the likely site, but
we do not isolate it, and a fixed graph does not fix the walk a model
performs over it. Those nine are also the questions the Metrics Store served
through its own path, so the set is selected on that architecture's success, and
its Sonnet 5 runs were truncated at 159 of 230. Three of the 39 questions need
content the graph does not model, ending in a decline or a wrong answer.
Agreement of 81\% on two models means about one question in five had disagreeing
repeats: the design bounds where nondeterminism enters rather than eliminating
it, and where it is wrong it is wrong identically, which removes run-to-run
variance as a signal for catching it.

\subsection{Maintenance results}
\label{sec:maintenance}

Appendix~\ref{app:whygraph} argues the payoff is truth-maintenance; the
companion study measures it as \textbf{blast radius} --- the number of distinct locations
that must change so the stored facts are consistent with a new truth and no
surviving statement contradicts it. Scope is fixed
to the graph's 27-metric catalog, yielding a
105-fact ledger as the fixed denominator. That fixes the comparison to the
graph's coverage rather than a midpoint: the skill documents 138 metric
definitions against the graph's 27, and the remainder is an ingestion cost this
same census prices at near-parity with prose. Seven changes were pre-registered
--- six maintenance types plus a no-op placebo --- alongside a disclosed
technical-identifier variant reported separately, with the rubric frozen
beforehand: a location counts only if leaving it unchanged would make the store
answer a ledger fact incorrectly.

\noindent\textbf{The mechanism, and what the ratio measures.} Median
16$\times$ across the six, 6/0/0 to the graph, 7$\times$ dropping the largest
gap, and the placebo forced zero edits in both stores. The graph touches one
site per update-type change because the fact has one home, while the prose skill
pays in proportion to how often it restated it --- 96 statements of one
governance rule. Read as risk, a fact restated \textit{k} times leaves up to
\textit{k}$-$1 latent contradictions if one copy is missed: 95 for that change,
against zero. The gap holds at $\geq$3$\times$ even counting whole files, and
the recorded diff shows the rubric declining an available site, since the raw
measure underlying it is a distinct fact and correctly stays unchanged.
Two caveats govern the census. First, the ledger is enumerated from the typed
graph, so facts the graph does not hold cannot appear in the denominator, and
our own reading is that the ratio primarily prices the \emph{prose} store's
blast radius. Second, both stores were authored for this study, so the prose
skill's restatement count --- 96 copies of one governance rule --- reflects how
that document was written rather than a measured property of documentation
practice. The ratio therefore establishes the mechanism --- restated facts
multiply edit sites, single-homed facts do not --- while its magnitude is a
function of restatement density in the store being replaced. The edited
location is one field in the metric catalog, the serialized form of the \DF{}
structure the engine reads, so a formula edit changes the authoritative
representation rather than a parallel copy; the one disclosed change reaching
engine code touches 8 sites, and no test edits are required.

The Baseline's retrieval tool was registered in the Context Graph's runtime and
never chosen across 558 tool-using runs; the informative routing figure is the
Metrics Store's, which given two coexisting paths chose its own in 29--64\% of
runs.

\noindent\textbf{Where the graph does not win.} Adding a metric is a near-tie at
1.3$\times$: four prose spots against one record plus two edges. The graph makes
maintaining knowledge cheaper, not authoring it --- consistent with
Table~\ref{tab:alternatives}'s ``cold-start cost: highest'' row, though the census
charges only per-metric authoring, never the ontology or engine work behind it.
A second lens, auditability, came back a tie: both stores returned recall 1.0 on
the only two dependency cones available, because this instance's cones are
shallow and the prose happened to name every related metric. It is reported as
an observation and not folded into the headline. The structural difference
survives the tie --- a graph traversal cannot miss an edge, where manual search
would degrade on deeper graphs --- but at this scope it is unmeasured.

\section{Limitations}
\label{sec:limitations}

Several things these studies cannot establish. Both run on the constructed
instance of Appendix~\ref{app:instance} (see \textbf{Data availability},
Section~\ref{sec:setup}), and three exposures follow from that: the baseline is
one we authored, so the accuracy and blast-radius gaps are gaps against this
prose skill rather than against a mature one; the questions were authored by the
same people who designed the graph, so coverage is plausibly favourable to it;
and the catalog is small --- 27 metrics, cones of depth 3 --- which is the
regime most favourable to a one-hop contract. Replication on a larger catalog
and an observed question log would tighten all three.

There is also no
causal isolation --- four things vary at once in the third architecture, and the
same-image control holds only between the other two. There is no statistical
claim: nine questions serve all three architectures, and the maintenance census
is deterministic over selected changes, so no $p$-values and no
frequency-weighted cost. Scope is one domain, one ontology, $n = 1$ per class:
the engine is ontology-agnostic by construction (Section~\ref{sec:rca}), so
transfer is an authoring exercise rather than a redesign, but the measurements
here are from this instance.

Section~\ref{sec:results} reports where the design does not win alongside each
measurement; in brief:
typed determinism without a graph wins outright on the nine shared questions for
one model; adding a metric is a near-tie; renaming a technical key touches 8 graph
sites against 0 in prose; auditability tied at this scope; and three of the 39
questions need content the graph does not model at all.

Two measurement caveats bound the numbers. Accuracy carries a relative
tolerance rather than exact match, and only the Context Graph's
latency is trace-measured; crediting the others the full disclosed polling overhead
leaves the ordering and a 4--5$\times$ gap intact.

\section{Conclusion}
\label{sec:conclusion}

Reliability here comes from the knowledge substrate rather than the prompt: one
typed metric per question, one hop of context, a deterministic cone walk for the
arithmetic, and exactly one home per fact. Appendix~\ref{app:invariants} gives the
five invariants and an instantiation recipe.


\appendix

\par\bigskip
  \hrule height 1pt
  \vspace{4pt}
  \noindent\hbox to \hsize{\hfil\bfseries\LARGE APPENDICES\hfil}\par
  \vspace{2pt}
  \hrule height 1pt
\par\bigskip

\section{The evaluated instance}
\label{app:instance}

\textit{This appendix records the supply-chain reporting instance that is both
the running example of the body and the testbed the two studies of
Section~\ref{sec:results} were run on. It is a constructed instance: every
metric, table, column, category value, formula, predicate, count and routing
entry below was authored for this paper, and its derivation shapes were chosen
to exercise the design's features rather than to mirror any particular existing
system (see \textbf{Data availability}, Section~\ref{sec:setup}). Readers
reproducing the framework should expect their own domain to differ in arity,
composition and governance density --- and because the measurements were taken
on exactly this instance, they inherit its particulars: catalog size, cone
depth, and governance density are all part of what the reported numbers
describe.}

\subsection{Instance counts}
\label{sec:counts}

\begin{itemize}
  \item \textbf{Metrics:} 8 base + 19 derived, for the 27-metric catalog the two
        studies of Section~\ref{sec:results} are scoped to. Arity
        varies deliberately: fourteen derived metrics are arity-2, three are
        arity-3 (weighted blends), and two are arity-1 (unit conversions). Three
        compose over other \emph{derived} metrics rather than over base
        measures, giving a cone of depth 3. The maintenance census enumerates
        105 ledger facts over these 27 metrics
        (Appendix~\ref{sec:census}); the prose skill it is compared
        against states 138 metric definitions, so 111 of those lie outside the
        graph's coverage and outside the census scope.
  \item \textbf{Guardrails:} four kinds (\texttt{mandated\_method},
        \texttt{disambiguation}, \texttt{validation},
        \texttt{negative\_trigger}). In this instance governance attaches most
        densely to Dimensions (where disambiguation lives), then assets,
        capabilities, metrics, and the routine.
  \item \textbf{Capabilities:} 7, each backing one question class (plus 1
        Routine for the composed deep-dive). A single engine (\amg{}) backs
        three via an \texttt{action} parameter --- ``one tool, three actions.''
\end{itemize}

\subsection{The lineage spine}
\label{sec:spine}

In this instance four tables feed three cubes, so the chain is
deliberately not 1:1 --- one cube unions two tables, which is the case that
makes asset-level provenance load-bearing:

\begin{codeblk}
(Source table) --FEEDS--> (MetricsAsset)
    --EXPOSES_MEASURE--> (base Metric)
        <--DERIVES_FROM-- (derived)
        <--DERIVES_FROM-- (derived of derived)
\end{codeblk}

\subsection{Worked example --- Perfect Order Rate (POR)}
\label{sec:por}

\texttt{POR = On-Time Rate $\times$ Damage-Free Rate}, a product of two derived
ratios rather than a single ratio over base measures. The definitions:

\begin{codeblk}
POR  (mul)                         ← depth-3 cone
├─ left  → On-Time Rate (derived, div)
│    ├─ numerator   → Deliveries {OnTime} (base)
│    │                  ← delivery cube ← scan table
│    └─ denominator → Deliveries {All}    (base)
│                       ← delivery cube ← scan table
└─ right → Damage-Free Rate (derived, div)
     ├─ numerator   → Cases Intact (derived, sub)
     │    ├─ minuend    → Cases {Shipped} (base)
     │    │                 ← case cube ← wms table
     │    └─ subtrahend → Cases {Damaged} (base)
     │                      ← case cube ← claims table
     └─ denominator → Cases {Shipped} (base)
\end{codeblk}

Note three properties the shape is chosen to exhibit, and which a
flatter instance would not: the top-level operator is a product, not a ratio;
\texttt{Cases \{Shipped\}} is referenced twice in one cone, so the engine must
not double-count it in attribution; and \texttt{Damage-Free Rate}'s numerator
crosses an asset boundary (\texttt{wms table} against \texttt{claims table}),
which is where a freshness guardrail is inherited from the later-arriving asset.
\texttt{POR} itself carries an empty filter and refuses a raw
\texttt{handling\_class} filter, which exists on the two case primitives with
different vocabularies and would silently return NULL.

\subsection{Compound-predicate slice --- ``Expedited Lanes''}
\label{sec:compound}

A slice, nesting the AND under a different column than the OR's leaf:

\begin{codeblk}
{ "op": "OR", "clauses": [
    { "col": "service_level",
      "values": ["Next Day"] },
    { "op": "AND", "clauses": [
        { "col": "carrier_type",
          "values": ["Linehaul Partner"] },
        { "col": "lane_class",
          "values": ["Expedited Tier 1",
                     "Expedited Tier 2"] } ] } ] }
\end{codeblk}

\subsection{Routing table}
\label{sec:routing}

\noindent The instance's routing table is Table~\ref{tab:routing}.

\begin{table}[t]
\centering
\caption{The instance's routing table: question class to Capability/Routine
to tool(s).}
\label{tab:routing}
\small
\begin{tabular}{@{}L{3.46cm}L{3.46cm}L{6.08cm}@{}}
\toprule
\textbf{Question class} & \textbf{Capability / Routine} & \textbf{Tool(s)} \\
\midrule
Direct metric lookup & Metric Lookup & \texttt{retrieve\_metrics} \\
\addlinespace[2pt]
Period comparison & Period Comparison & \texttt{code\_interpreter} \\
\addlinespace[2pt]
Why did it change & Root Cause Analysis & \amg{} (causal\_chain) \\
\addlinespace[2pt]
Rate/Volume/Mix & RVM Analysis & \texttt{rate\_volume\_mix} + \texttt{code\_interpreter} \\
\addlinespace[2pt]
What-if scenario & What-If Simulation & \amg{} (scenario) \\
\addlinespace[2pt]
Anomaly detection & Anomaly Scan & \amg{} (anomaly) \\
\addlinespace[2pt]
Produce deliverable & Operations Write-Up & \texttt{code\_interpreter} + \texttt{send\_email} \\
\addlinespace[2pt]
Full service-level YoY deep dive & \textit{Routine} (composed) & (all of the above) \\
\bottomrule
\end{tabular}
\end{table}

\subsection{Known instance cleanups}
\label{sec:cleanups}

\noindent\textit{These are the cleanup classes the framework surfaces, written
against the instance above.}

\begin{itemize}
  \item One MetricsAsset (a claims source) is declared but unwired --- tag as
        scaffold.
  \item Some \texttt{validation} guardrails are documented data contradictions
        --- split into \texttt{known\_conflict} kind.
  \item Scope-dependent cohort definitions materialized for one scope only;
        others in prose --- add scoped nodes.
  \item Prose guardrail + executable slice state the same rule with no linking
        edge --- add one.
  \item Hierarchy-level integer suffixes do not reflect tree depth --- the
        declared role is authoritative.
\end{itemize}

\section{Comparison methodology}
\label{app:method}

The body reports what the two studies measured. This appendix records \emph{how},
so each figure in Section~\ref{sec:results} can be read with its denominator, its
tolerance, and the judgment it carries. Throughout, ``the warehouse'' and ``the
prose skill'' mean the artifacts of Appendix~\ref{app:instance}, both
constructed for this study (\textbf{Data availability},
Section~\ref{sec:setup}).

\subsection{The three architectures}
\label{sec:arch}

All three receive the same questions against the same warehouse. What
differs is where business knowledge lives and who computes the answer.

\begin{table}[t]
\centering
\caption{The three architectures compared in both studies.}
\label{tab:arch}
\small
\begin{tabular}{@{}L{2.76cm}L{3.31cm}L{3.47cm}L{3.47cm}@{}}
\toprule
\textbf{Architecture} & \textbf{Business knowledge} & \textbf{Retrieval} &
\textbf{Computation and topology} \\
\midrule
Baseline &
Prose skill document, loaded per run &
SQL semantic layer (\texttt{semanticLayerQuery}) &
LLM-written Python in a code interpreter; planner + executor \\
\addlinespace[2pt]
Metrics Store &
Prose skill document, loaded per run &
Typed metrics store (\texttt{list/retrieve\_metrics}) &
Deterministic derivation engine; planner + executor \\
\addlinespace[2pt]
Context Graph (this design) &
Typed metric graph, resolved per question --- no prose skill &
One graph walk (value, structure, activate) &
Graph-governed derivation, single agent \\
\bottomrule
\end{tabular}
\end{table}

\noindent\textbf{Naming.} The runtime study calls this design's implementation
the Context Graph; the maintenance study calls it System~B. Both are the
architecture of Sections~\ref{sec:answers}--\ref{sec:retrieval} instantiated on
the reporting domain of Appendix~\ref{app:instance}. Their ``prose skill'' is a
reporting skill document standing in for an incumbent prose knowledge base --- a
few thousand lines across several files, authored in the style such documents
are usually written in, with definitions and governance rules restated wherever
the narrative needed them. Because it was authored for this study, its length
and its restatement density are study parameters rather than observations; see
Section~\ref{sec:limitations}.

\subsection{Runtime study --- questions, design, and scoring}
\label{sec:runtimemethod}

\noindent\textbf{Question selection.} 66 questions were authored against the
instance in the style a domain subject-matter expert would ask them,
each carrying a numeric reference answer produced by a
SQL query against the warehouse, with the SQL stored alongside. 46 were run and
39 scored. The first cut removed 20 variance-decomposition questions, which
Appendix~\ref{sec:routing} routes to a shared tool in every architecture and
therefore cannot discriminate between them --- a filter that concentrates the
scored set on discriminating questions and simultaneously removes the one class
where this design holds no advantage by construction. The remaining seven were
dropped for cause: two mis-tagged when authored, one whose reference period
predates every architecture's data, and four whose reference answers failed
validation against their own SQL.

\begin{table}[t]
\centering
\caption{Runtime study design parameters.}
\label{tab:design}
\footnotesize
\begin{tabular}{@{}L{3.4cm}L{4.1cm}@{}}
\toprule
\textbf{Design parameter} & \textbf{Value} \\
\midrule
Questions scored & 39 (of 66 authored, 46 run) \\
\addlinespace[2pt]
Architectures & 3 \\
\addlinespace[2pt]
Models & Opus 4.6, Opus 4.8, Sonnet 5 \\
\addlinespace[2pt]
Repeats per condition & 5 \\
\addlinespace[2pt]
Runs planned / executed & 2,070 / 1,999 \\
\addlinespace[2pt]
Correctness tolerance & 0.5\% relative to the reference answer \\
\addlinespace[2pt]
Isolation & Strictly serial; fresh session per run, no shared memory or
conversation state \\
\bottomrule
\end{tabular}
\end{table}

The 71 missing runs are all in the Metrics Store / Sonnet 5 cell, which executed
159 of 230 planned runs before a host failure ended it early; no partial data is
included. Three models are used because routing behaviour was observed to differ
between models on identical prompts. No architecture received model-specific
tuning, and the model is pinned per cell and verified inside the container before
each cell's first run.

\subsection{What each metric conditions on}
\label{sec:conditions}

\noindent See Table~\ref{tab:conditions}.

\begin{table}[t]
\centering
\caption{Each reported metric, its denominator, and the judgment it carries.}
\label{tab:conditions}
\small
\begin{tabular}{@{}L{2.31cm}L{5.77cm}L{4.92cm}@{}}
\toprule
\textbf{Metric} & \textbf{Definition and denominator} &
\textbf{Judgment it carries} \\
\midrule
Accuracy &
Share of runs whose numeric answer matches the reference within 0.5\%. Reported
two ways: own-path runs (answered through the architecture's own retrieval path)
and all planned runs ($\div$195 per condition, charging every decline, timeout
and off-path run as a failure). &
The 0.5\% relative tolerance, in place of exact match. \\
\addlinespace[3pt]
Consistency &
Share of questions whose repeats land on the same verdict. Covers questions with
at least three scored repeats. &
None beyond accuracy's. Note the eligible-question count is 37--39 for Baseline
and Context Graph but only 11--24 for the Metrics Store, so its column rests on
a much smaller base. \\
\addlinespace[3pt]
Latency &
Median wall-clock seconds per answered question. &
Mixed instrumentation --- only the Context Graph is trace-measured. Crediting
the others the full 10 s of disclosed polling overhead leaves the ordering and a
4--5$\times$ gap intact. \\
\addlinespace[3pt]
Organization efficiency &
Two families: cost of use (data-tool calls and tokens per run, plus runs
answered with no human turn) and cost of change (edit sites per change
request). &
Tool sequences and token counts carry no scoring judgment. Edit sites are a
deterministic census over pre-registered changes. \\
\bottomrule
\end{tabular}
\end{table}

\subsection{Maintenance study --- the edit-site census}
\label{sec:census}

Appendix~\ref{app:whygraph} argues the payoff is truth-maintenance; this study
measures it as \emph{blast radius} --- the number of distinct locations that must
change for one business fact to change. The two stores under census are the
prose skill and the typed graph described above. Scope is the graph's 27-metric catalog
(Appendix~\ref{sec:counts}), yielding a 105-fact ledger; the 111 further metric
definitions the prose skill states lie outside the graph's coverage
and outside the census. The change set was pre-registered before measurement.

\begin{table}[t]
\centering
\caption{The pre-registered change set, including the null-control placebo.}
\label{tab:census}
\small
\begin{tabular}{@{}L{3.55cm}L{3.15cm}L{3.15cm}L{3.15cm}@{}}
\toprule
\textbf{Change request} & \textbf{Prose skill} & \textbf{Typed graph} &
\textbf{Ratio} \\
\midrule
Tighten a guardrail & 96 & 1 & 96$\times$ \\
\addlinespace[2pt]
Redefine a formula & 39 & 1 & 39$\times$ \\
\addlinespace[2pt]
Rescope (add a region) & 25 & 1 & 25$\times$ \\
\addlinespace[2pt]
Display rename & 7 & 1 & 7$\times$ \\
\addlinespace[2pt]
Retire a metric & 5 & 1 & 5$\times$ \\
\addlinespace[2pt]
Add a metric & 4 & 3 & 1.3$\times$ \\
\addlinespace[2pt]
Placebo (null control) & 0 & 0 & --- \\
\bottomrule
\end{tabular}
\end{table}

Section~\ref{sec:results} reports the resulting counts. One disclosure belongs
here rather than there: a coverage gap was found and excluded from the census
rather than counted as a win for either side --- one metric present in the graph
is absent from the prose entirely.

\subsection{Controls and limits}
\label{sec:limits}

\noindent\textbf{The control, and its limit.} Baseline and Metrics Store run one
container image, the store gated by client identifier, so no build version and
no unintended prompt drift separates them. The Context Graph runs a separate
image, single-agent, with no prose skill. Nothing below
escapes that bundle; what varies is how much scoring judgment each row carries
--- tool sequences and tokens carry none, accuracy carries the tolerance,
latency carries mixed instrumentation.

Values are Opus 4.6 / Opus 4.8 / Sonnet 5. Accuracy carries two denominators
because own-path scoring conditions on delivery: own-path runs are those answered
through the architecture's own retrieval path, while all-planned-runs divides by
the 195 runs per condition, charging every decline, timeout and off-path run as a
failure. The ordering holds under both. Verdict agreement covers questions with at least three scored
repeats, so its eligible-question count is 37--39 for the outer two architectures
but only 11--24 for the Metrics Store. Only the Context Graph's latency is
trace-measured; crediting the others the full 10 s of disclosed polling overhead
leaves the ordering and a 4--5$\times$ gap intact.

\noindent The limits of what these studies can establish are stated in
Section~\ref{sec:limitations}.

\section{Type system and design-alternative reference}
\label{app:types}

\begin{table}[t]
\centering
\caption{Each design commitment and the result observed alongside it.}
\label{tab:commitments}
\small
\begin{tabular}{@{}L{4.62cm}L{1.15cm}L{7.23cm}@{}}
\toprule
\textbf{Design commitment} & \textbf{Section} & \textbf{Observed alongside it} \\
\midrule
One-hop context, engine-owned compute cone & \ref{sec:retrieval} &
1--2 tool calls, 3.0--7.3$\times$ fewer tokens, lowest latency \\
\addlinespace[2pt]
Computation lives in edges; one generic engine & \ref{sec:walking} &
Highest repeat agreement; formula change is a pure data edit \\
\addlinespace[2pt]
One governed resolution per question & \ref{sec:safety} &
98--100\% answered with no human turn; explicit declines on coverage gaps \\
\addlinespace[2pt]
Each fact lives in exactly one typed node & \ref{app:whygraph} &
16$\times$ median blast radius, range 1.3--96$\times$, 6/0/0 \\
\bottomrule
\end{tabular}
\end{table}

\begin{figure}[t]
\centering
\includegraphics[width=\textwidth]{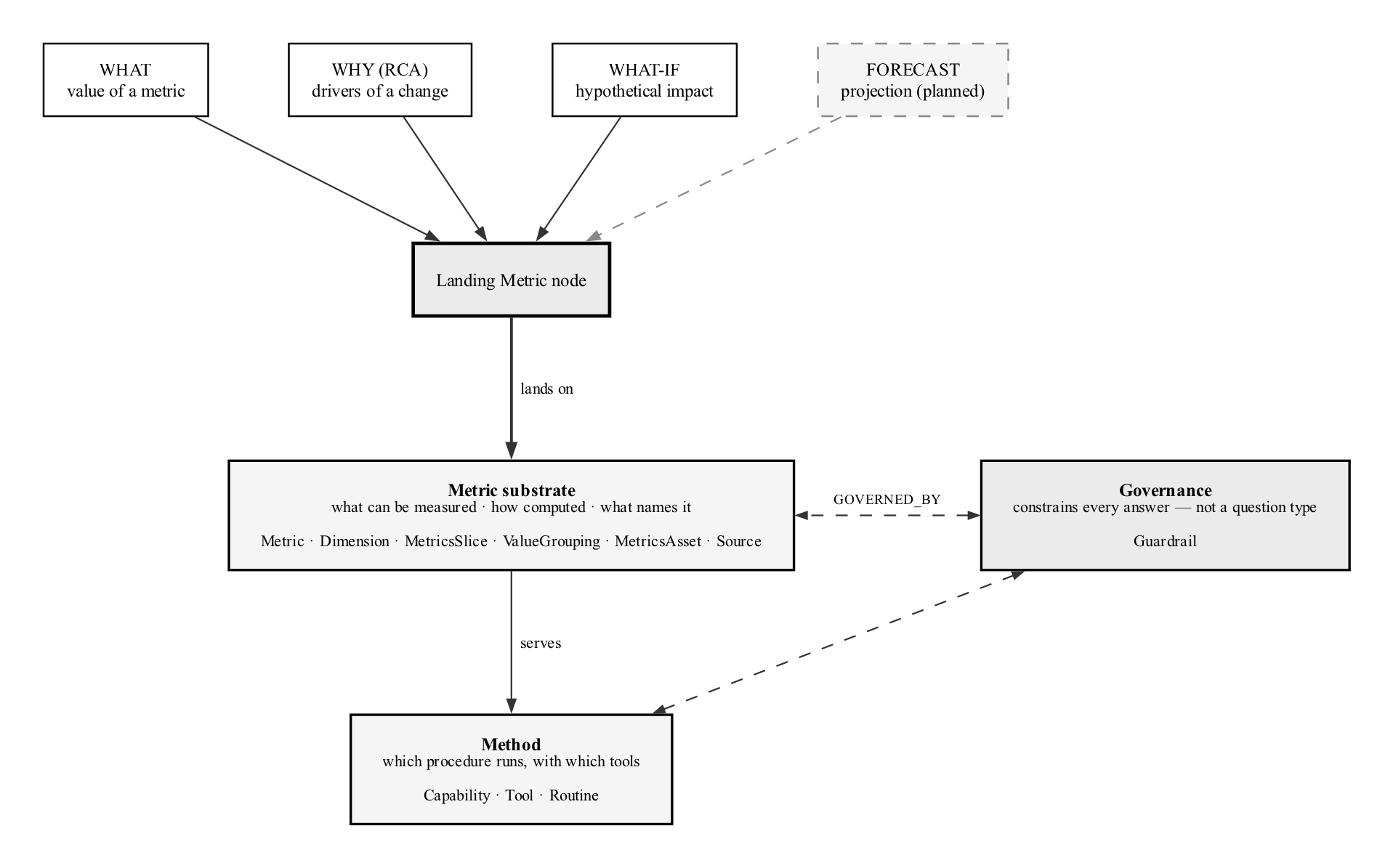}
\caption{\textbf{The answer path.} Question types (top) converge on a landing
Metric node; the metric substrate answers ``what can be measured and how it is
computed''; the method layer picks the procedure; governance constrains every
step without being a question type itself.}
\label{fig:path}
\end{figure}

\begin{table}[t]
\centering
\caption{\textbf{Latency} --- median wall-clock seconds per answered question.}
\label{tab:latency}
\footnotesize
\setlength{\tabcolsep}{3.5pt}
\begin{tabular}{@{}L{1.35cm}L{1.25cm}L{1.5cm}L{1.5cm}L{1.35cm}@{}}
\toprule
\textbf{Model} & \textbf{Base\-line} & \textbf{Metrics Store} & \textbf{Context Graph} & \textbf{Graph vs Baseline} \\
\midrule
Opus 4.6 & 131 s & 81 s & 30 s & 4.4$\times$ faster \\
Opus 4.8 & 131 s & 80 s & 24 s & 5.5$\times$ faster \\
Sonnet 5 & 144 s & 92 s & 27 s & 5.3$\times$ faster \\
\bottomrule
\end{tabular}
\end{table}

\begin{table}[t]
\centering
\caption{\textbf{Consistency} --- repeats of the same question landing on the
same verdict.}
\label{tab:consistency}
\footnotesize
\setlength{\tabcolsep}{4pt}
\begin{tabular}{@{}L{1.6cm}L{1.75cm}L{2.0cm}L{2.0cm}@{}}
\toprule
\textbf{Model} & \textbf{Baseline} & \textbf{Metrics Store} & \textbf{Context Graph} \\
\midrule
Opus 4.6 & 85\% (33/39) & 82\% (9/11)  & 97\% (37/38) \\
Opus 4.8 & 64\% (25/39) & 58\% (14/24) & 81\% (30/37) \\
Sonnet 5 & 72\% (28/39) & 72\% (13/18) & 81\% (30/37) \\
\bottomrule
\end{tabular}
\end{table}

\begin{figure}[t]
\centering
\includegraphics[width=0.92\textwidth]{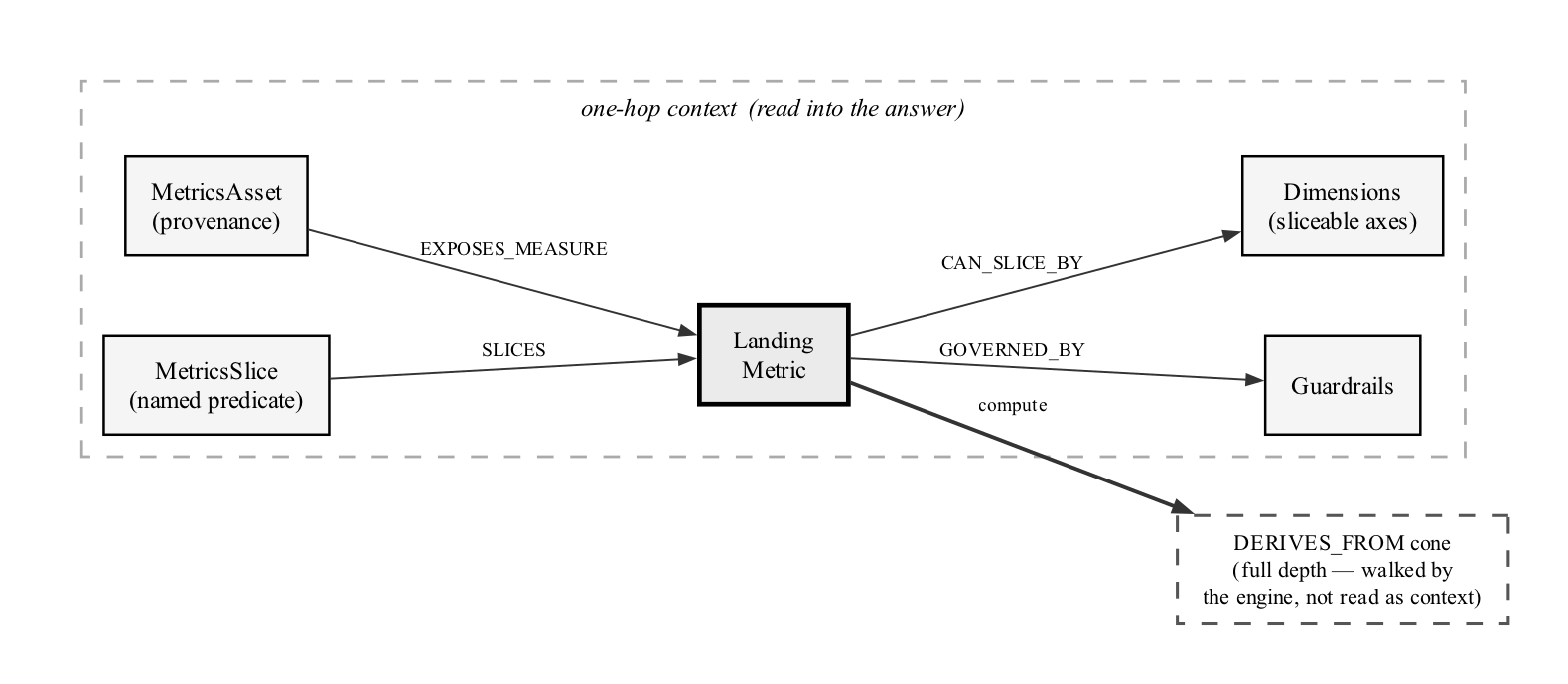}
\caption{\textbf{One-hop context versus the engine-owned compute cone.} The
agent reads context at one hop; the \DF{} cone is handed to the engine, which
walks it to full depth. Context depth is bounded to 1; compute depth is the
engine's business.}
\label{fig:onehop}
\end{figure}

\noindent The reference tables and schematics cited in
Sections~\ref{sec:answers}--\ref{sec:retrieval} are collected here.

\begin{table}[t]
\centering
\caption{The four question types the graph is built to answer.}
\label{tab:qtypes}
\small
\begin{tabular}{@{}L{2.00cm}L{5.08cm}L{5.92cm}@{}}
\toprule
\textbf{Question type} & \textbf{The user asks\ldots} & \textbf{How the graph serves it} \\
\midrule
\textbf{WHAT} &
``What was \textit{X}?'' --- a metric's value for a scope and period. &
Land on the metric; read its one-hop context; return the value. \\
\addlinespace[2pt]
\textbf{WHY} (RCA) &
``Why did \textit{X} change?'' --- the drivers of a move. &
Land on the metric; the engine walks its computation cone and ranks drivers. \\
\addlinespace[2pt]
\textbf{WHAT-IF} &
``What happens to \textit{X} if \textit{Y} changes?'' --- a hypothetical. &
Land on the metric; the engine propagates the change through the cone. \\
\addlinespace[2pt]
\textbf{FORECAST} \textit{(planned)} &
``Where is \textit{X} heading?'' --- a projection. &
The metric and its cone are already the right anchor for a time-series model. \\
\bottomrule
\end{tabular}
\end{table}

\begin{figure}[t]
\centering
\includegraphics[width=0.92\columnwidth]{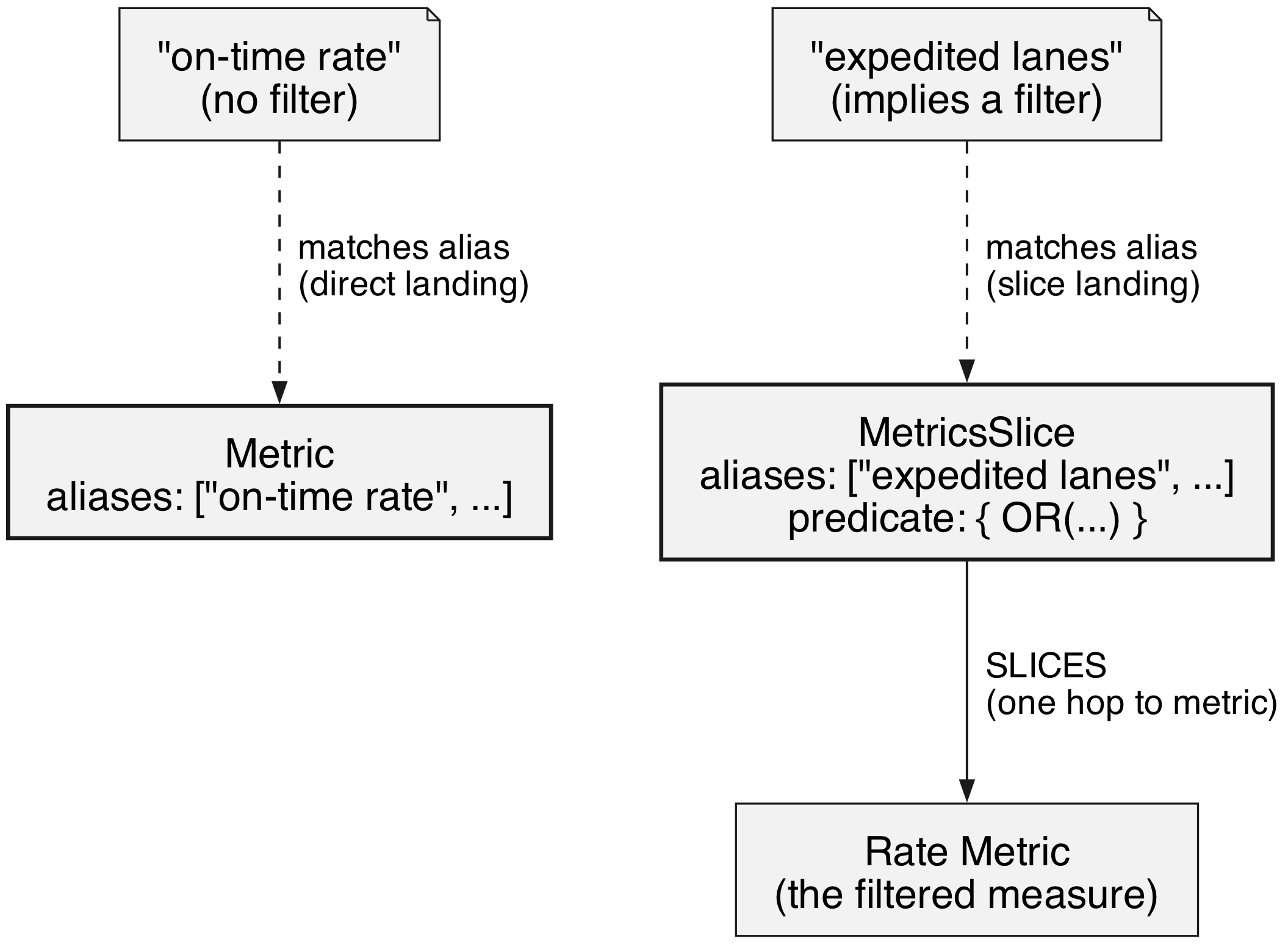}
\caption{\textbf{The two vocabulary routes.} Unfiltered phrasing folds into a
metric's aliases; phrasing that implies a filter becomes a MetricsSlice carrying
the predicate, reached in one hop via \SL{}.}
\label{fig:vocab}
\end{figure}

\begin{figure}[t]
\centering
\includegraphics[width=0.98\textwidth]{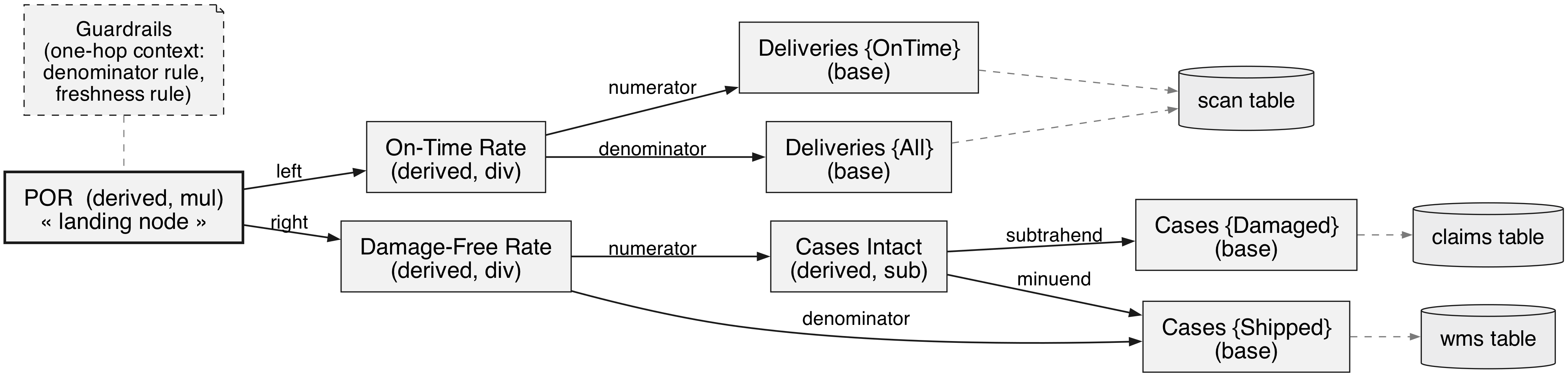}
\caption{\textbf{Schematic of a Why (RCA) traversal.} The engine recurses the
\DF{} cone --- landing metric $\rightarrow$ its parents $\rightarrow$ their
parents --- grounding in the raw tables. Guardrails are read once as one-hop
context; they are not part of the recursion. (Running example:
Appendix~\ref{sec:por}.)}
\label{fig:rca}
\end{figure}

\begin{table}[tp]
\centering
\caption{The three layers of the ontology and the node types that populate each.}
\label{tab:layers}
\small
\begin{tabular}{@{}L{2.46cm}L{5.77cm}L{4.77cm}@{}}
\toprule
\textbf{Layer} & \textbf{Role} & \textbf{Node types} \\
\midrule
\textbf{Metric substrate} &
What can be measured, how each number is computed, and what words name it ---
the landing surface for every question. &
Metric, Dimension, MetricsSlice, ValueGrouping, MetricsAsset, Source \\
\addlinespace[2pt]
\textbf{Method} &
Which procedure runs for a given question, and with which tools. &
Capability, Tool, Routine \\
\addlinespace[2pt]
\textbf{Governance} &
The rules that constrain how a metric may be computed, sliced, or scoped ---
so the answer is correct. &
Guardrail \\
\bottomrule
\end{tabular}
\end{table}

\begin{table}[tp]
\centering
\caption{The ten node types and their agent contracts.}
\label{tab:nodetypes}
\small
\begin{tabular}{@{}L{3.31cm}L{4.85cm}L{4.85cm}@{}}
\toprule
\textbf{Type} & \textbf{What it is} & \textbf{Agent reads it when\ldots} \\
\midrule
\textbf{Metric} \textit{(landing surface)} &
A measurable quantity --- a \textit{base} primitive (raw measure) or
\textit{derived} formula. Carries vocabulary aliases. &
It has decided which quantity is asked about; NL lands here by matching
aliases. \\
\addlinespace[2pt]
\textbf{Dimension} &
A sliceable/filterable axis bound to a physical column. &
It needs the legal group-by / filter axes, and the values. \\
\addlinespace[2pt]
\textbf{MetricsSlice} \textit{(vocabulary + predicate)} &
A named, reusable predicate. Carries the aliases for the filtered
sub-population it names. &
The question names a filtered category rather than a raw metric. \\
\addlinespace[2pt]
\textbf{ValueGrouping} &
A named bucket of dimension values, with members and scope. &
The question uses a named cohort. \\
\addlinespace[2pt]
\textbf{Guardrail} &
A governance rule as a first-class node (kind + rule text). &
\textit{Always}, before computing or rendering --- to enforce constraints. \\
\addlinespace[2pt]
\textbf{Capability} \textit{(classification target)} &
An analytical method plus its intake contract (required inputs, output shape,
few-shot examples). &
To classify the question, validate inputs, pick tool(s). \\
\addlinespace[2pt]
\textbf{Tool} &
A concrete callable with a parameter schema. &
Only after a Capability is chosen --- to get the exact invocation. \\
\addlinespace[2pt]
\textbf{MetricsAsset} &
A queryable data surface exposing base measures and owning dimensions. &
To ground a base metric and reach asset-level guardrails. \\
\addlinespace[2pt]
\textbf{Source} &
An upstream system-of-record table feeding an asset. &
Only for provenance questions. \\
\addlinespace[2pt]
\textbf{Routine} &
A composed, multi-step workflow with its own intake contract. &
The question matches the workflow's contract; fails closed if unmet. \\
\bottomrule
\end{tabular}
\end{table}

\begin{table}[tp]
\centering
\caption{The twelve edge types, their signatures, and their traversal class.}
\label{tab:edgetypes}
\small
\begin{tabular}{@{}L{2.84cm}L{3.94cm}L{1.26cm}L{4.96cm}@{}}
\toprule
\textbf{Edge} & \textbf{Signature} & \textbf{Class} & \textbf{Traversed when\ldots} \\
\midrule
\GB{} &
\{Dimension, MetricsAsset, Metric, Capability, Routine\} $\rightarrow$ Guardrail &
context & A node is touched; collect its rules. \\
\addlinespace[2pt]
\DF{} & Metric $\rightarrow$ parent Metric & compute &
Why / What-if; the engine walks to full depth. \\
\addlinespace[2pt]
\CSB{} & Metric $\rightarrow$ Dimension & context &
The agent needs legal axes. \\
\addlinespace[2pt]
\SL{} & MetricsSlice $\rightarrow$ Metric & context &
A slice matched --- one hop back to the metric. \\
\addlinespace[2pt]
\HD{} & MetricsAsset $\rightarrow$ Dimension & context &
Resolving a dimension's physical column. \\
\addlinespace[2pt]
\GVO{} & ValueGrouping $\rightarrow$ Dimension / ValueGrouping & context &
Expanding a cohort to values. \\
\addlinespace[2pt]
\IT{} & Capability $\rightarrow$ Tool & routing &
Dereference the tool(s) to fire. \\
\addlinespace[2pt]
\UM{} & Routine $\rightarrow$ Metric & routing &
Load a Routine's metric pack. \\
\addlinespace[2pt]
\FE{} & Source $\rightarrow$ MetricsAsset & context &
Provenance / freshness. \\
\addlinespace[2pt]
\EM{} & MetricsAsset $\rightarrow$ base Metric & context &
Ground a base metric. \\
\addlinespace[2pt]
\CO{} & Routine $\rightarrow$ Capability & routing &
Execute the Routine's step chain. \\
\addlinespace[2pt]
\ED{} & Dimension $\rightarrow$ Dimension & context &
Join two data surfaces on the same facet. \\
\bottomrule
\end{tabular}
\end{table}

\begin{table}[t]
\centering
\caption{RAG over prose, a skill/SOP file, and a typed graph, compared on the
dimensions that matter once knowledge starts changing.}
\label{tab:alternatives}
\small
\begin{tabular}{@{}L{2.21cm}L{3.70cm}L{3.31cm}L{3.78cm}@{}}
\toprule
\textbf{Dimension} & \textbf{RAG over prose} & \textbf{Skill / SOP file} & \textbf{Typed graph} \\
\midrule
\textbf{Add knowledge} &
Append anywhere; re-chunk and re-embed. No structure enforced. &
Insert a paragraph. &
Instantiate a typed node + edges. \textit{If it fits no type, that is a
signal.} \\
\addlinespace[2pt]
\textbf{Update one fact} &
Grep every restatement, edit each, re-embed; miss one $\rightarrow$ stale chunk
retrieves. &
Ctrl-F; same hazard. &
Edit \textbf{one} node. No re-embed. Queryable blast radius. \\
\addlinespace[2pt]
\textbf{Right rule fires} &
Hope it ranks in top-$k$. &
Must be noticed among thousands of lines. &
\textbf{Structurally bound} via \GB{}. Traversal, not attention. \\
\addlinespace[2pt]
\textbf{Auditability} &
Text diff; no per-fact provenance. &
Coarse blame history. &
Per-node version/status; ``what governs X?'' is a query. \\
\addlinespace[2pt]
\textbf{Cold-start cost} &
\textbf{Lowest} --- paste and embed. &
Low --- one doc. &
\textbf{Highest} --- design the ontology, author nodes. \\
\bottomrule
\end{tabular}
\end{table}

\section{Design principles and invariants}
\label{app:invariants}

These hold for \textit{any} instantiation, regardless of domain:

\begin{itemize}
  \item \textbf{A filtered business word is a MetricsSlice, never a flat alias}
        --- so the per-word filter survives.
  \item \textbf{Retrieval reads context at one hop and lets the engine walk the
        compute cone to full depth}, collecting guardrails up the spine.
        Always-on domain checks fire before any traversal.
  \item \textbf{Fail-closed intake gates stay structured} --- a Guardrail or
        first-class input contract, fired before execution, never buried in
        free-text.
  \item \textbf{``How to call'' guidance references Guardrails and tool schemas}
        rather than restating rules; anything that can change an answer's
        correctness is a Guardrail node, not prose.
  \item \textbf{Governance is attached, queryable, and single-source} --- one
        rule, one node, many targets.
\end{itemize}

\subsection*{To instantiate this framework in a new domain}
\addcontentsline{toc}{subsection}{To instantiate this framework in a new domain}

\begin{itemize}
  \item Identify the base measures (raw data surfaces).
  \item Declare derived metrics as \DF{} edges with per-leg filters.
  \item Attach vocabulary --- unfiltered words as aliases, filtered words as
        MetricsSlices.
  \item Author guardrails (mandated methods, disambiguations, scope refusals,
        validations).
  \item Wire Capabilities to Tools; compose Routines from Capabilities.
\end{itemize}

The resulting graph immediately supports What / Why / What-if questions via the
one-hop + engine architecture, and extends to Forecast when a time-series model
is added alongside the existing engine.


\section{Why a graph rather than prose}
\label{app:whygraph}

This machinery could be approximated with RAG or a skill file. The reason to pay
the graph's up-front cost is what happens when knowledge changes.

\noindent\textbf{Organizing.} A fact that \textit{fits} slots in cleanly --- a
new derived metric is one node + two edges, immediately walkable by the engine.
A fact that \textit{doesn't} fit is a signal: a soft interpretive caveat is not
a metric or a resolution --- testing it against the guardrail kinds forces the
author to decide if it is a rule or just context.

\noindent\textbf{Maintaining.} A freshness-window change is one edit to one
Guardrail, governing all surfaces at once. In prose the same fact is restated
wherever period selection appears; miss one chunk and the agent asserts both the
old and new rule depending on what retrieves.

\noindent\textbf{Honest counter-view.} The graph costs more up front, resists
unstructured nuance (the mitigation: rich node properties plus a thin prose
sidecar for soft context), and pays a real migration cost when the
\textit{ontology itself} must change. And it still needs an LLM for language at
the edges. The graph handles the correctness-critical middle deterministically;
the LLM does language at the boundaries.

\noindent \textbf{Bottom line.} For a correctness-critical analytics agent, the payoff of
the typed graph is truth-maintenance: knowledge is admitted only when it fits a
type, and each fact lives in one node, so change is a single edit --- not a
grep-and-re-embed.

Table~\ref{tab:alternatives} is argued, not measured; Section~\ref{sec:results} measures it ---
the blast radius of the ``update one fact'' row, and the runtime cost of the
retrieval rule that produces it.


\end{document}